\documentclass[lettersize,journal]{IEEEtran}

\usepackage{amsmath,amsfonts,amssymb}
\usepackage{booktabs}
\usepackage{cite}
\usepackage{graphicx}
\usepackage{pifont}
\usepackage[table]{xcolor}
\usepackage{url}
\usepackage{algorithm}
\usepackage{algpseudocode}

\algrenewcommand{\algorithmicrequire}{\textbf{Input:}}
\algrenewcommand{\algorithmicensure}{\textbf{Output:}}

\definecolor{lightgreen}{HTML}{F2FEF2}

\begin{document}

\title{EpiSelect: Episodic Memory-Based Selection for Long Video Moment Localization
}

\author{Yisen~Feng, Haoyu~Zhang, Meng~Liu,~\IEEEmembership{Member,~IEEE,}
Qiaohui~Chu, Weili~Guan,~\IEEEmembership{Senior Member,~IEEE,}
and~Liqiang~Nie,~\IEEEmembership{Fellow,~IEEE}%
\thanks{Yisen Feng and Liqiang Nie are with the School of Computer Science and Technology, Harbin Institute of Technology (Shenzhen), Shenzhen 518055, China (e-mail: yisenfeng.hit@gmail.com; nieliqiang@gmail.com).}%
\thanks{Haoyu Zhang and Qiaohui Chu are with the School of Computer Science and Technology, Harbin Institute of Technology (Shenzhen), Shenzhen 518055, China, and Pengcheng Laboratory, Shenzhen 518000, China (e-mail: zhang.hy.2019@gmail.com; qiaohuichu8599@gmail.com).}%
\thanks{Meng Liu is with the School of Software, Shandong University, Jinan 250101, China (e-mail: mengliu.sdu@gmail.com).}%
\thanks{Weili Guan is with the School of Information Science and Technology, Harbin Institute of Technology (Shenzhen), Shenzhen 518055, China and the Shenzhen Loop Area Institute, Shenzhen 518045, China (e-mail: honeyguan@gmail.com).}%
\thanks{Corresponding authors: Meng Liu and Liqiang Nie.}%
}

\maketitle

\begin{abstract}
Multimodal large language models (MLLMs) have shown potential for video understanding, yet long video moment localization remains challenging due to limited visual token budgets and context length. Existing MLLM-based approaches commonly adopt coarse-to-fine localization, where sparse observations at the coarse stage may fail to distinguish the target moment from temporally nearby or semantically similar hard negatives. To address this limitation, we propose \textbf{EpiSelect}, an episodic memory-based selection framework for long video moment localization. EpiSelect first obtains a compact set of candidate segments from a conventional temporal localizer and then performs fine-grained reasoning with an MLLM. Each candidate is processed over multiple turns to construct episodic memory, which progressively preserves query-relevant and temporally organized evidence. The MLLM then jointly examines the candidate segments and their fine-grained episodic memories to select the best-matching segment. To optimize this long-horizon reasoning process, we further introduce a step-wise policy optimization strategy with confidence-aware scoring and localized credit assignment, providing dense supervision under group relative policy optimization (GRPO). Extensive experiments across three long-video localization benchmark settings demonstrate that EpiSelect achieves state-of-the-art performance while maintaining favorable efficiency and consistent gains across different candidate generators.
Our code is available at \url{https://github.com/Yisen-Feng/EpiSelect}.
\end{abstract}


\section{Introduction}
\label{sec: Introduction}
Video moment localization aims to identify the temporal segment in an untrimmed video that best corresponds to a given natural language query. As a fundamental task in video understanding, accurate temporal localization allows downstream systems to focus on query-relevant content and provides a compact basis for reasoning over long videos~\cite{liu2025videomind,zhang2025thinking}. Earlier approaches~\cite{Zhang2020b,liu2025aggregate} typically learn to predict temporal boundaries from visual-textual representations. Although effective on established benchmarks, these methods largely rely on implicit feature matching and provide limited explicit reasoning over the visual evidence underlying a localization decision.

\begin{figure}[t]
  \centering
  \includegraphics[width=\linewidth]{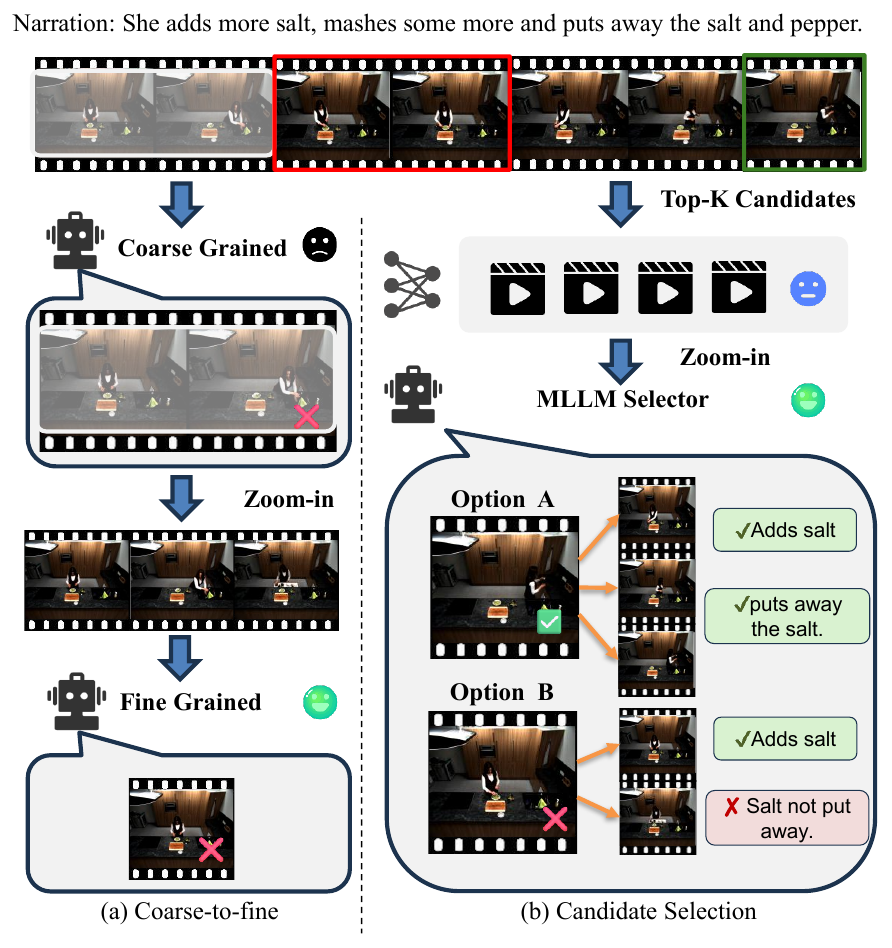}
  \caption{Comparison between conventional coarse-to-fine localization and the proposed EpiSelect paradigm. Green and red boxes denote the correct and incorrect candidate segments, respectively.} 
  \label{fig: introduction}
\end{figure}

The recent emergence of Multimodal Large Language Models (MLLMs) provides a new paradigm for video moment localization. Benefiting from strong open-vocabulary perception and cross-modal reasoning capabilities, MLLMs can formulate localization as an explicit reasoning process over semantically meaningful visual and textual evidence. This capability is particularly appealing when temporally adjacent or semantically similar video segments must be carefully distinguished. However, applying MLLMs to long videos remains challenging. Densely sampling a long video quickly exhausts the available visual token budget and context length. Existing MLLM-based methods therefore commonly adopt a coarse-to-fine strategy~\cite{li2025universalvideotemporalgrounding,hannan2025revisionllm}, as illustrated in Fig.~\ref{fig: introduction}, where a coarse stage first identifies a rough temporal region from sparsely sampled observations and a subsequent stage refines its boundaries at a finer temporal granularity. However, sparse observations may miss subtle but discriminative visual evidence, making it difficult to distinguish the target moment from temporally nearby or semantically similar hard negatives. When several segments appear plausible, deciding which one best matches the query requires comparing fine-grained evidence across them. This raises a key question: \textit{how can fine-grained evidence among candidate moments be preserved and compared under the context constraints of MLLMs?}


To address this problem, we propose \textbf{EpiSelect}, which reformulates long-video localization as selecting from a compact set of candidate moments through MLLM reasoning over episodic memories. Specifically, a pretrained video moment localization model first generates candidate segments, after which an MLLM performs detailed reasoning to identify the candidate that best matches the query. This design combines the efficient temporal proposal capability of conventional localization models with the semantic reasoning capability of MLLMs. However, candidate segments themselves can still span long durations, making it impractical to densely encode all candidates within a single MLLM context.

The core of EpiSelect is therefore a two-stage reasoning framework based on episodic memory. In the first stage, \textit{Episodic Memory Construction}, each candidate segment is partitioned into temporally consecutive blocks and processed sequentially. At each turn, the MLLM observes the current video block together with the query and accumulated memory from previous turns, progressively converting raw visual observations into compact, query-relevant, and temporally organized episodic evidence. In the second stage, \textit{Evidence Synthesis}, the model jointly reasons over the candidate segments and their episodic memories and performs cross-candidate evidence comparison to produce the final prediction. In this way, EpiSelect preserves fine-grained evidence over long candidate segments without requiring long contexts.

The multi-turn reasoning process, however, introduces another challenge for reinforcement learning. When supervision is provided only through a terminal reward based on the final localization result, the learning signal is sparse and offers little information about which intermediate decisions contribute to success or failure. Reliable credit assignment therefore becomes difficult as the reasoning trajectory grows longer. This leads to a second question: \textit{how can informative supervision be propagated throughout the multi-turn reasoning process?}


To address this challenge, we introduce a step-wise policy optimization strategy that provides localized supervision at both intermediate and final decision points. We first construct a confidence-aware score that jointly considers candidate localization quality, relevance correctness, and prediction confidence. Based on this score, we provide step-wise scoring rewards for intermediate and final decisions and introduce a step-wise credit signal that propagates the final localization outcome to earlier reasoning turns. We further perform group-relative normalization independently at each decision point to account for heterogeneous reward distributions across different reasoning states. Extensive experiments on public video moment localization benchmarks demonstrate the effectiveness of EpiSelect and its generalization across different candidate generators and evaluation settings.


Our contributions can be summarized as follows:
\begin{itemize}
  \item We propose \textit{EpiSelect}, an episodic memory-based selection framework for long video moment localization that performs fine-grained MLLM reasoning over candidate proposals, enabling effective candidate comparison and hard-negative discrimination under long-context constraints.

 
  \item We develop a step-wise policy optimization strategy with confidence-aware scoring, step-wise credit assignment, and step-wise group-relative normalization to alleviate reward sparsity in multi-turn reasoning.

  \item Extensive experiments on public benchmarks demonstrate the effectiveness of \textit{EpiSelect} and its strong generalization across different candidate generators.
\end{itemize}

\section{Related Work}

\subsection{MLLM-based Video Moment Localization}
Existing MLLM-based video moment localization methods can be broadly categorized according to their training paradigms into training-free~\cite{xu2026hitea}, supervised fine-tuning, and reinforcement learning approaches.

\emph{Training-free methods} typically adopt a two-stage pipeline that first converts video content into textual descriptions using an MLLM and then performs temporal localization through similarity matching or language-based reasoning. Similarity-based approaches~\cite{xu2024vtg,xu2025zero,zheng2024training} encode the query and textualized video segments using a pretrained text encoder and identify the segment with the highest semantic similarity. In contrast, reasoning-based approaches~\cite{chen2023grounding} use LLMs to reason over textual video descriptions and localize the video segment corresponding to the query. LifelongMemory~\cite{wang2023lifelongmemory} further structures this context by filtering and consolidating the descriptions into query-relevant episodic memory.

\begin{figure*}[t]
  \centering
  \includegraphics[width=\linewidth]{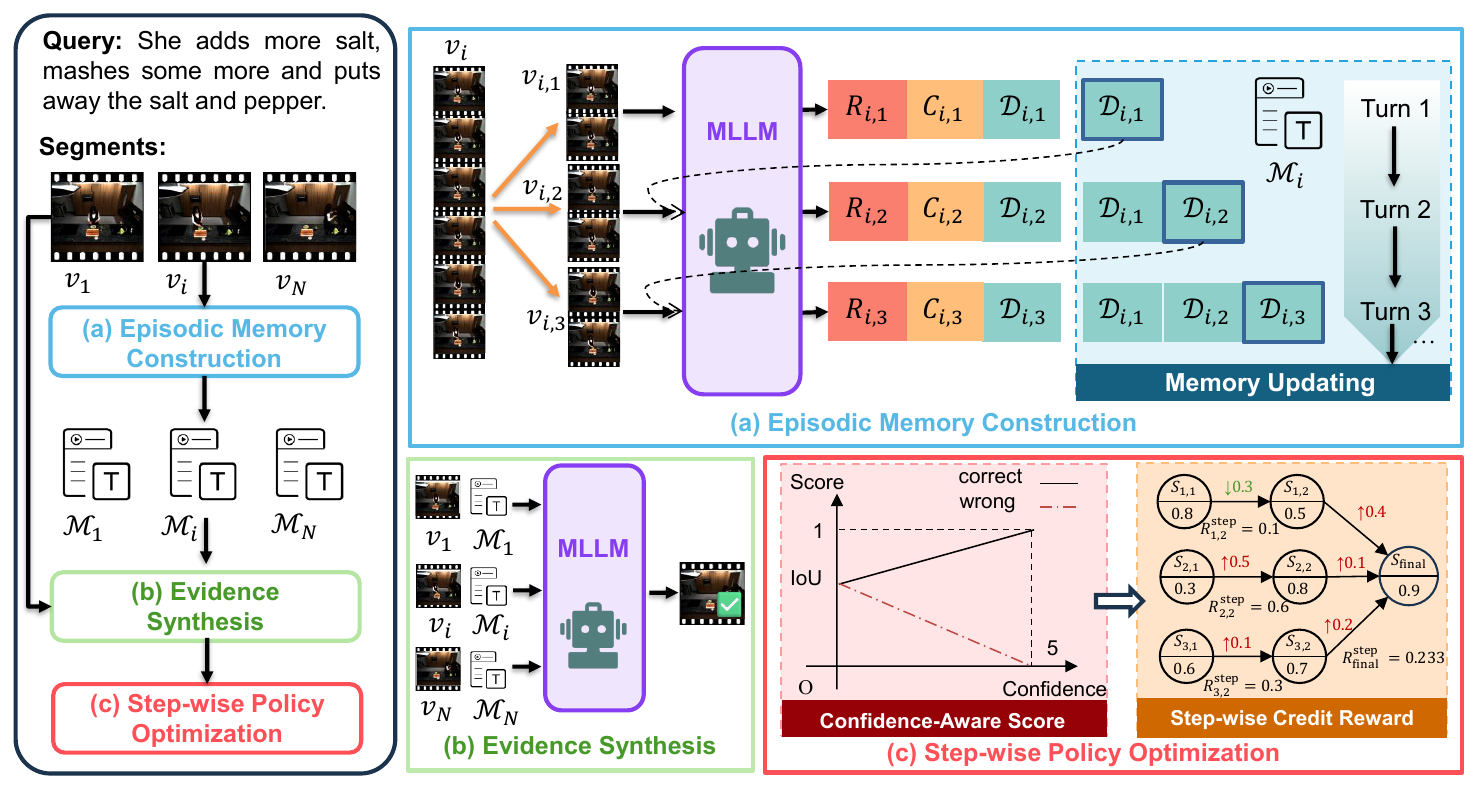}
 \caption{ Overview of the proposed framework. (a) Episodic Memory Construction sequentially processes temporal video blocks and progressively accumulates query-relevant evidence into structured episodic memories. (b) Evidence Synthesis jointly reasons over the candidate segments and their fine-grained episodic memories to perform cross-candidate comparison and final selection. (c) Step-wise Policy Optimization provides dense supervision by combining confidence-aware scoring, step-wise credit assignment, and step-wise group-relative normalization. }
  \label{fig: model}
\end{figure*}

\emph{Supervised fine-tuning methods} can be further categorized according to how temporal information is represented, including no explicit time encoding, implicit timestamp encoding, and explicit timestamp encoding. Methods without explicit temporal encoding~\cite{huang2024vtimellm} sample a fixed number of frames and directly predict normalized temporal boundaries, requiring the model to infer temporal relations from visual context. Implicit timestamp encoding methods~\cite{Ren_2024_CVPR,zeng2025timesuite,guo2025vtg,bai2025qwen2} incorporate temporal information into visual representations by making frame-level features timestamp-aware. In contrast, explicit timestamp encoding methods~\cite{huang2024lita,chen2024timemarker,meinardus2025chrono,pmlr-v306-zheng26l,zhang2025videollama} expose temporal information directly to the language model, typically by interleaving timestamp tokens with visual inputs. This representation allows temporal localization to be formulated more naturally within the autoregressive reasoning process. Along this direction, UniTime~\cite{li2025universalvideotemporalgrounding} introduces multi-granularity timestamp interleaving, partitioning long videos into temporal segments and inserting segment-level timestamps to reduce sequence length while retaining temporal cues.

\emph{Reinforcement learning-based methods} further optimize MLLMs using task-specific rewards~\cite{Zheng_2026_ICML} instead of relying solely on supervised autoregressive objectives. 
Time-R1~\cite{wang2025timer1posttraininglargevision} applies Group Relative Policy Optimization (GRPO)~\cite{deepseek-math} to temporal grounding. 
VideoChat-R1~\cite{li2025videochat} further examines the role of intermediate reasoning across video understanding tasks. 


Despite these advances, most existing approaches reason over video inputs or textual video representations. For direct video reasoning, limited visual token budgets can lead to sparse observations that omit subtle but discriminative evidence, particularly when candidate moments are temporally nearby or semantically similar. Training-free reasoning over textual memories reduces the visual context burden, but memory construction and intermediate reasoning are not optimized under the final localization objective, which can limit their alignment with the downstream localization task. In contrast, our method first obtains a compact set of candidate segments and then performs fine-grained candidate-level reasoning through episodic memory construction and cross-candidate evidence synthesis. To preserve these discriminative details under limited context, our memory construction sequentially processes temporal blocks, conditioning evidence extraction on both the query and accumulated memory. This design enables detailed comparison among candidate moments to distinguish target moments from semantically similar hard negatives without requiring the MLLM to densely process the entire long video in a single pass. We further align memory construction and intermediate reasoning with downstream candidate selection through step-wise policy optimization guided by the final localization objective.

\subsection{Reinforcement Learning for Multimodal Reasoning}
Recent advances have demonstrated the effectiveness of reinforcement learning (RL) in improving reasoning capabilities. Representative approaches, including GRPO~\cite{deepseek-math} and its variants such as DAPO~\cite{yu2025dapo}, primarily optimize reasoning trajectories using outcome-oriented reward signals. While effective for improving final-task performance, such rewards provide limited supervision for attributing success or failure to individual intermediate decisions, making credit assignment challenging in long-horizon reasoning.

To provide denser supervision, some recent methods~\cite{cao2026spatialdreamer} explore multiple intermediate reasoning branches through tree-structured sampling. However, extending such exploration to multi-turn video reasoning can incur rapidly increasing computational costs as the number of turns and candidate branches grows. In contrast, our method directly assigns localized rewards to intermediate decisions along each sampled trajectory. By combining confidence-aware scoring with step-wise credit assignment, it provides dense supervision for multi-turn long-video reasoning without requiring explicit branching over intermediate reasoning states.

\section{Method}
\subsection{Overview}
\label{subsect: Problem Formulation}
Given a text query $q$ and a set of $N$ non-overlapping candidate segments $V=\{v_i\}_{i=1}^{N}$ produced by a video moment localization model~\cite{feng2025object,mu2024snag,Zhang2020b}, our goal is to identify the candidate that best matches the query. To this end, we propose \textbf{EpiSelect}, an episodic memory-based selection framework that performs fine-grained MLLM reasoning, as illustrated in Fig.~\ref{fig: model}.

EpiSelect consists of two reasoning stages. In the first stage, \textit{Episodic Memory Construction} (Section~\ref{subsection: Dynamic Episodic Memory Construction}), each candidate segment is partitioned into shorter temporal blocks and processed sequentially over multiple interaction turns. At each turn, the model observes the current video block together with the query and accumulated memory, allowing fine-grained visual evidence to be progressively converted into a compact and temporally structured episodic representation. In the second stage, \textit{Evidence Synthesis} (Section~\ref{subsection: Analyse and Answer}), the model jointly reasons over the candidate segments and their episodic memories to synthesize query-relevant evidence and select the best-matching segment. This design separates fine-grained evidence extraction from cross-candidate decision making. To effectively optimize this multi-turn reasoning process, we further introduce a \textit{Step-wise Policy Optimization} strategy (Section~\ref{subsection: Reward Function}) that provides localized supervision to intermediate and final decisions.


\subsection{Episodic Memory Construction}
\label{subsection: Dynamic Episodic Memory Construction}

The goal of this stage is to progressively transform each candidate segment into a compact, temporally structured episodic memory through multi-turn processing. Rather than repeatedly retaining or reprocessing all previously observed video content, the model preserves historical information only through the accumulated episodic memory and processes the current video block at each turn. In this way, raw visual observations from earlier turns are replaced by compact textual evidence, substantially reducing the context burden when reasoning over long video segments.

Specifically, each candidate segment $v_i$ is partitioned into $N_i$ temporally consecutive blocks $\{v_{i,j}\}_{j=1}^{N_i}$ of fixed duration. The blocks are then processed sequentially by the MLLM~\cite{bai2025qwen3vltechnicalreport}. At the $j$-th turn, the model takes the current block $v_{i,j}$, the accumulated memory $\mathcal{M}_{i,j-1}$, and the query $q$ as input, and generates a structured output: 
\begin{equation}
\label{eq: block output}
O_{i,j}=[\mathcal{D}_{i,j};R_{i,j};C_{i,j}]=\mathrm{MLLM}(v_{i,j},\mathcal{M}_{i,j-1},q),
\end{equation}
where $\mathcal{M}_{i,j-1}$ summarizes the evidence observed from the preceding $j-1$ blocks.
The output $O_{i,j}$ contains three components. First, $\mathcal{D}_{i,j}$ is a concise description of the query-relevant events and visual evidence observed in the current block. These descriptions are accumulated over time to form the episodic memory used in the subsequent Evidence Synthesis stage (Section~\ref{subsection: Analyse and Answer}). Second, $R_{i,j}$ denotes an intermediate binary relevance judgment indicating whether the evidence observed up to the current turn supports matching candidate $v_i$ to query $q$, where \texttt{true} and \texttt{false} are encoded as $1$ and $0$, respectively. Third, $C_{i,j}\in[0,5]$ represents the model's confidence in this intermediate relevance judgment. The pair $(R_{i,j},C_{i,j})$ is used only during training to construct intermediate supervision for the proposed step-wise reward function (Section~\ref{subsection: Reward Function}).


After each turn, the episodic memory is updated by appending the temporal location and textual evidence extracted from the current block: 
\begin{equation}
\label{eq: memory update}
\mathcal{M}_{i,j}=[\mathcal{M}_{i,j-1};[s_{i,j},e_{i,j}];\mathcal{D}_{i,j}],
\end{equation}
where $s_{i,j}$ and $e_{i,j}$ denote the start and end timestamps of $v_{i,j}$, respectively. The initial memory is defined as an empty sequence, i.e., $\mathcal{M}_{i,0}=\varnothing$. 

After all $N_i$ blocks have been processed, the final episodic representation of candidate $v_i$ is given by  $\mathcal{M}_i = \mathcal{M}_{i, {N_i}}$.

\subsection{Evidence Synthesis}
\label{subsection: Analyse and Answer}
After constructing the episodic memory for each candidate segment, the Evidence Synthesis stage compares the candidates to identify the segment that best matches the query.

Specifically, the MLLM~\cite{bai2025qwen3vltechnicalreport} receives the query $q$ together with each candidate segment and its corresponding episodic memory to produce the final structured output
\begin{equation}
\label{eq: evidence synthesis}
O_{\mathrm{final}}=[\mathcal{T};\hat{y};C_{\mathrm{final}}]=\mathrm{MLLM}\!\left(\{(v_i,\mathcal{M}_i)\}_{i=1}^{N},q\right),
\end{equation}
where $\mathcal{T}$ denotes the joint analysis of the candidate segments and their fine-grained episodic memories. Based on this global evidence synthesis, the model produces the final prediction $\hat{y}\in\{1,\ldots,N\}$, where $\hat{y}$ denotes the index of the selected candidate segment. In addition, $C_{\mathrm{final}}\in[0,5]$ represents the model's confidence in the final prediction.

Unlike block-wise relevance judgments, which are conditioned on partially observed evidence during memory construction, the final prediction is made after all candidate memories have been constructed. This separation allows the model to first preserve fine-grained temporal evidence within individual candidates and subsequently perform holistic cross-candidate comparison for the final decision.

\subsection{Step-wise Policy Optimization}
\label{subsection: Reward Function}
Long-horizon video reasoning involves multiple intermediate decisions before the final candidate selection, making supervision based solely on the final prediction inherently sparse. To provide more informative credit throughout the reasoning trajectory, we propose a step-wise policy optimization strategy that evaluates the quality of both intermediate and final decisions and assigns step-wise rewards accordingly.


\subsubsection{Confidence-Aware Score} We first define a confidence-aware score that jointly considers the temporal quality of a candidate segment, the correctness of the relevance judgment, and the confidence associated with that judgment. Let $y=\arg\max_{i\in\{1,\ldots,N\}}\mathrm{IoU}_i$, where $\mathrm{IoU}_i=\mathrm{IoU}(v_i,g)$ denotes the temporal intersection over union between candidate segment $v_i$ and the ground-truth segment $g$. Accordingly, the target relevance label of candidate $v_i$ is $z_i=\mathbb{I}\{i=y\}$, where $\mathbb{I}\{\cdot\}$ denotes the indicator function.

For the output produced at the $j$-th turn of candidate $v_i$, we define \begin{equation} \label{eq: confidence score} 
\begin{aligned} S_{i,j} &=\mathcal{S}_i(C_{i,j},R_{i,j})\\ 
&= \begin{cases} \mathrm{IoU}_i +\dfrac{1-\mathrm{IoU}_i}{5}C_{i,j}, & R_{i,j}=z_i,\\[0.7em] \mathrm{IoU}_i -\dfrac{\mathrm{IoU}_i}{5}C_{i,j}, & R_{i,j}\neq z_i, \end{cases} 
\end{aligned} 
\end{equation} 
where $R_{i,j}$ and $C_{i,j}\in[0,5]$ denote the intermediate relevance judgment and its confidence, respectively.
The score uses $\mathrm{IoU}_i$ as the reference value and modulates it according to prediction correctness and confidence. For a correct relevance judgment, increasing confidence moves the score from $\mathrm{IoU}_i$ toward $1$; for an incorrect judgment, increasing confidence moves the score from $\mathrm{IoU}_i$ toward $0$. Consequently, the score rewards confident correct decisions while penalizing overconfident errors, providing a confidence-sensitive signal for intermediate credit assignment.

The final decision is evaluated using the same scoring function. Since the final prediction $\hat{y}$ selects one candidate from $N$ candidates, we express it as a set of binary relevance decisions $\{\mathbb{I}\{i=\hat{y}\}\}_{i=1}^{N}$ and define: \begin{equation} \label{eq: final score} 
S_{\mathrm{final}} = \frac{1}{N} \sum_{i=1}^{N} \mathcal{S}_i \left( C_{\mathrm{final}}, \mathbb{I}\{i=\hat{y}\} \right). 
\end{equation} 
This formulation provides a unified scoring criterion for both intermediate relevance judgments and the final candidate selection.
Based on these scores, we construct three complementary reward components: \textit{Step-wise Scoring Reward}, \textit{Step-wise Credit Reward}, and \textit{Format Reward}.

\textbf{1) Step-wise Scoring Reward.} We directly use the confidence-aware score as a dense reward at each decision point:
\begin{equation}
\label{eq: scoring reward}
R^{\mathrm{score}}_x = S_x, \quad x\in\{(i, j), \mathrm{final}\},
\end{equation}
where $x$ denotes either an intermediate decision $(i,j)$ during memory construction or the final decision in evidence synthesis. This reward provides direct supervision on the quality and confidence of each individual decision.

\textbf{2) Step-wise Credit Reward. 
} 
While the scoring reward directly evaluates the relevance judgment at each turn, the evidence generated at the same turn is retained in memory and used in subsequent reasoning and final candidate selection. We therefore supplement the scoring reward with a step-wise credit reward that incorporates the final outcome into the supervision of intermediate outputs.

For candidate $v_i$, we treat $S_{i,j}$ as the potential that reflects the quality of the relevance assessment after observing the $j$-th block. We define the incremental score change at turn $j$ as:
\begin{equation} \label{eq: incremental localization reward} 
r_{i,j} = S_{i,j}-S_{i,j-1}, 
\end{equation} 
where $S_{i,0}=0$. We append the shared final score to each candidate's score sequence by setting $S_{i,N_i+1}=S_{\mathrm{final}}$, which gives the terminal difference $r_{i,N_i+1}=S_{\mathrm{final}}-S_{i,N_i}$.
We then define the step-wise credit reward at turn $j$ as the undiscounted reward-to-go of these score-difference rewards: \begin{equation}
\label{eq: block localization reward}
R^{\mathrm{step}}_{i, j}= \sum_{t=j}^{N_i+1} r_{i, t}=\sum_{t=j}^{N_i+1} (S_{i, t}-S_{i, t-1})=S_{\mathrm{final}}-S_{i, j-1}.
\end{equation}
This reward-to-go incorporates the final localization outcome into the supervision of each intermediate output, thereby propagating the final localization signal to earlier turns.

For the Evidence Synthesis stage, the final decision is made by jointly reasoning over the candidate segments and their episodic memories. We therefore measure the gain introduced by cross-candidate evidence synthesis relative to the average terminal score of the individual candidate trajectories:
\begin{equation} \label{eq: final localization reward} R^{\mathrm{step}}_{\mathrm{final}} = S_{\mathrm{final}} - \frac{1}{N} \sum_{i=1}^{N}S_{i,N_i}. 
\end{equation} 
A positive value indicates that jointly synthesizing evidence across candidate memories improves the decision score beyond the average quality of the independently accumulated candidate-level evidence.


\textbf{3) Format Reward.} In addition to decision quality, reliable reinforcement learning requires the generated outputs to remain structurally valid and consistently parseable. During Episodic Memory Construction, the model is required to generate 
\begin{verbatim}
<description> ... </description>
<relevance> ... </relevance>
<confidence> ... </confidence>
\end{verbatim}
whereas the Evidence Synthesis stage uses
\begin{verbatim}
<thinking> ... </thinking>
<answer> ... </answer>
<confidence> ... </confidence>
\end{verbatim}
We define the format reward as:
\begin{equation}
\label{eq: format reward}
R^{\mathrm{format}}_x = \mathbb{I} \left\{ O_x\ \mathrm{has\ the\ required\ format} \right\},
\end{equation}
where $O_x$ denotes the generated output at decision point $x$, with $x\in\{(i,j),\mathrm{final}\}$. This reward encourages consistent structured generation throughout the multi-turn reasoning process.

The overall reward at each decision point is defined as:
\begin{equation}
\label{eq: combined reward}
R_x = R^{\mathrm{score}}_x + R^{\mathrm{step}}_x + R^{\mathrm{format}}_x.
\end{equation}

\subsubsection{Step-wise GRPO Optimization
}
We optimize the MLLM using GRPO. A direct normalization of rewards across different turns can be suboptimal because intermediate decisions are conditioned on substantially different reasoning states and may exhibit different reward distributions. We therefore perform group-relative normalization separately at each decision point.

For each training instance, we sample $G$ complete reasoning trajectories. At a given decision point $x$, the advantage of the $k$-th trajectory is computed by normalizing its reward against those obtained by the other trajectories at the same decision point:
\begin{equation}
\label{eq: turn advantage}
A_x^{(k)}=\frac{R_x^{(k)}-\mathrm{mean}(\{R_x^{(k)}\}_{k=1}^G)}
{\mathrm{std}(\{R_x^{(k)}\}_{k=1}^G)},
\end{equation}
where $R_x^{(k)}$ denotes the reward of the $k$-th sampled trajectory at decision point $x$.

Let $s_x^{(k)}$ denote the model context at decision point $x$ and $O_x^{(k)}$ the corresponding generated output. The importance ratio is defined as:
\begin{equation} \label{eq: importance ratio} \rho_x^{(k)}(\theta) = \frac{ \pi_{\theta} \left( O_x^{(k)}\mid s_x^{(k)} \right) }{ \pi_{\theta_{\mathrm{old}}} \left( O_x^{(k)}\mid s_x^{(k)} \right) }. \end{equation}
The resulting optimization objective is: 
\begin{equation} \label{eq: grpo objective}
\begin{aligned} 
&\mathcal{J}(\theta) = \mathbb{E} \Bigg[ \frac{1}{G} \sum_{k=1}^{G} \frac{1}{|X|} \sum_{x\in X} \Bigg(  \min \Big[ \rho_x^{(k)}(\theta)A_x^{(k)},\\ 
& \mathrm{clip} \big( \rho_x^{(k)}(\theta), 1-\epsilon, 1+\epsilon \big) A_x^{(k)} \Big]-\beta \mathbb{D}_{\mathrm{KL}}(\pi_\theta\parallel \pi_{\mathrm{ref}}) \Bigg) \Bigg], 
\end{aligned} 
\end{equation}
where $X= \left\{ (i,j)\mid i=1,\ldots,N,\; j=1,\ldots,N_i \right\} \cup \{\mathrm{final}\}$ is the set of all decision points, $\epsilon$ is the clipping coefficient, $\beta$ controls the KL regularization strength, and $\pi_{\mathrm{ref}}$ denotes the reference policy.
By computing group-relative advantages independently at each decision point, the proposed optimization avoids directly comparing rewards produced under heterogeneous reasoning contexts and provides more localized learning signals for multi-turn video reasoning. Algorithm~\ref{alg: reranking} summarizes the overall framework, including the two-stage inference pipeline and the step-wise policy optimization procedure used for training.

\begin{algorithm}[t] 
\caption{Inference and training of EpiSelect} \label{alg: reranking} \footnotesize \begin{algorithmic}[1] 
\Require Query $q$, candidate segments $V=\{v_i\}_{i=1}^{N}$, and MLLM policy $\pi_\theta$; ground-truth moment $g$ and group size $G$ for training. 
\Ensure Selected candidate index $\hat y$ and confidence $C_{\mathrm{final}}$ for inference; updated policy $\pi_\theta$ for training. 
\Statex \textbf{// Inference with $\pi_\theta$} 
\Statex \textbf{Stage 1: Episodic Memory Construction} 
\For{$i=1$ \textbf{to} $N$}\label{algline: inference start} 
\State Partition $v_i$ into $N_i$ consecutive temporal blocks $\{v_{i,j}\}_{j=1}^{N_i}$. 
\State Initialize episodic memory $\mathcal{M}_{i,0}\leftarrow\varnothing$. 
\For{$j=1$ \textbf{to} $N_i$} 
\State Generate $\mathcal{D}_{i,j}$, $R_{i,j}$, and $C_{i,j}$ using Eqn.~\eqref{eq: block output}.
\State Update $\mathcal{M}_{i,j}$ using Eqn.~\eqref{eq: memory update}. 
\EndFor 
\State Set $\mathcal{M}_i\leftarrow \mathcal{M}_{i,N_i}$. 
\EndFor 
\Statex \textbf{Stage 2: Evidence Synthesis} 
\State\label{algline: inference end} Generate $\mathcal{T}$, $\hat y$, and $C_{\mathrm{final}}$ from $\{(v_i,\mathcal{M}_i)\}_{i=1}^{N}$ and $q$ using Eqn.~\eqref{eq: evidence synthesis}. \State 
\Return $\hat y$, $C_{\mathrm{final}}$ 
\Statex \textbf{// Training with Step-wise Policy Optimization} 
\State Sample $G$ complete trajectories with rollout policy $\pi_{\theta_{\mathrm{old}}}$ by executing lines~\ref{algline: inference start}--\ref{algline: inference end}. 
\State Compute $\mathrm{IoU}_i=\mathrm{IoU}(v_i,g)$ for all candidates and set $y=\arg\max_i \mathrm{IoU}_i$. 
\For{each trajectory $k=1,\ldots,G$} 
\State Compute $S_{i,j}^{(k)}$ and $S_{\mathrm{final}}^{(k)}$ using Eqns.~\eqref{eq: confidence score} and~\eqref{eq: final score}. 
\State Compute $R_{x}^{\mathrm{score},(k)}$ using Eqn.~\eqref{eq: scoring reward}. \State Compute $R_{x}^{\mathrm{step},(k)}$ using Eqns.~\eqref{eq: block localization reward} and~\eqref{eq: final localization reward}. 
\State Compute $R_{x}^{\mathrm{format},(k)}$ using Eqn.~\eqref{eq: format reward}. \State Combine the reward components to obtain $R_x^{(k)}$ using Eqn.~\eqref{eq: combined reward}. 
\EndFor 
\State Compute $A_x^{(k)}$ by normalizing $\{R_x^{(k)}\}_{k=1}^{G}$ independently at each decision point $x$ using Eqn.~\eqref{eq: turn advantage}. 
\State Update $\theta$ by maximizing the GRPO objective in Eqn.~\eqref{eq: grpo objective}. 
\end{algorithmic} 
\end{algorithm}

\section{Experiments}
\begin{table}[t]
  \caption{Performance comparison on TACoS. The best results are highlighted in bold, and $^*$ denotes results reproduced using the officially released code.}
  \label{tab: TACoS}
  \centering
  \resizebox{0.48\textwidth}{!}{
  \begin{tabular}{llccc}
    \toprule
    Method&Venue &R1@0.3 & R1@0.5 &mIoU   \\
    \midrule
    VSLNet& \textcolor{gray}{\small ACL'20}&29.61&24.27&-\\
     2D-TAN& \textcolor{gray}{\small AAAI'20}&37.29&25.32&25.19\\
     UniVTG&\textcolor{gray}{\small ICCV'23}&51.44&34.97&33.60\\
     Tri-MRF& \textcolor{gray}{\small TMM'24}&52.44&41.49&-\\
     DPHANet& \textcolor{gray}{\small TMM'24}&47.01&34.12&-\\
     MESM& \textcolor{gray}{\small AAAI'24}&52.69&39.52&-\\
     MRNet& \textcolor{gray}{\small MM'24}&55.41&38.54&-\\
     SnAG$^*$& \textcolor{gray}{\small CVPR'24}&55.56&45.14& 41.67 \\	
     DeCafNet&\textcolor{gray}{\small CVPR'25} &57.36 &46.79&-\\
     OSGNet&\textcolor{gray}{\small CVPR'25} &66.43 & 55.77 & 50.89 \\
     UniTime-SP& \textcolor{gray}{\small NeurIPS'25}&61.18&48.31&45.02\\
     UniTime-Full& \textcolor{gray}{\small NeurIPS'25}&66.91&55.14&50.00\\
     FDAP& \textcolor{gray}{\small TMM'26}&-&40.74&37.16\\
     DGER& \textcolor{gray}{\small TMM'26}&54.46&41.72&38.90\\
     Object-Centric& \textcolor{gray}{\small AAAI'26}&58.50&47.70&43.10\\
     HieraMamba& \textcolor{gray}{\small CVPR'26}&59.59&48.99&-\\
    \rowcolor{lightgreen}
     EpiSelect& &\textbf{68.81} & \textbf{57.59} & \textbf{52.76} \\		
     
    \bottomrule
  \end{tabular}
  }
\end{table}
\subsection{Experimental Settings}
\subsubsection{Datasets} We evaluate our method under three widely used benchmarks: TACoS~\cite{regneri-etal-2013-grounding} and Ego4D-NLQ v1/v2~\cite{grauman2022ego4d}.
TACoS contains 127 cooking videos with an average duration of 368 seconds and is built upon the MPII Cooking Composite Activities dataset~\cite{rohrbach2012script}. Following 2D-TAN~\cite{Zhang2020b}, we used 9,790, 4,436, and 4,001 video-query pairs for training, validation, and testing, respectively.
Ego4D-NLQ contains long-form egocentric videos paired with natural language queries. Version v1 consists of 1,659 videos with 11,279, 3,874, and 4,004 video-query pairs for training, validation, and testing, respectively. Version v2 expands the dataset to 2,018 videos and contains 13,847, 4,552, and 4,004 pairs for the corresponding splits after adding new data and filtering noisy annotations. Both versions share the same test set. The average video duration is approximately 500 seconds.

\subsubsection{Metrics}  Following prior work~\cite{li2025universalvideotemporalgrounding,lin2023univtg}, we report Recall@1 at IoU thresholds of 0.3 and 0.5, denoted as R1@0.3 and R1@0.5, respectively. R1@$m$ measures the percentage of queries for which the IoU between the top-1 prediction and the ground-truth moment is at least $m$. We additionally report mean IoU (mIoU), computed as the average IoU between the top-1 prediction and the ground truth over all queries.


\subsubsection{Baselines}  We compared our method with a broad range of video moment localization approaches, including VSLNet~\cite{Zhang2020}, 2D-TAN~\cite{Zhang2020b}, UniVTG~\cite{lin2023univtg}, InternVideo~\cite{chen2022internvideo}, CONE~\cite{hou2023cone}, Tri-MRF~\cite{wang2024gist}, DPHANet~\cite{chen2024dphanet}, MESM~\cite{liu2024towards}, MRNet~\cite{hu2024maskable}, SnAG~\cite{mu2024snag}, DeCafNet~\cite{lu2025decafnet}, FDAP~\cite{zhang2026textual}, DGER~\cite{kuai2026dynamic}, Object-Centric~\cite{li2026object}, and HieraMamba~\cite{an2026hieramamba}. We also included strong pretraining-based approaches, including NaQ~\cite{ramakrishnan2023naq}, RGNet~\cite{hannan2023rgnet}, EgoEnv~\cite{nagarajan2023egoenv}, and OSGNet~\cite{feng2025object}. In addition, we compared with UniTime~\cite{li2025universalvideotemporalgrounding}, which uses task-specific post-pretraining, and TimeLens-8B~\cite{zhang2026timelens} as MLLM-based temporal grounding baselines. Results marked with $^*$ are reproduced using the officially released code.

\subsubsection{Implementation Details}  We adopt Qwen3-VL-Instruct-8B~\cite{bai2025qwen3vltechnicalreport} as the base MLLM and OSGNet~\cite{feng2025object} as the candidate generator. For each query, we first obtain the five highest-scoring candidate segments from OSGNet and greedily retain a non-overlapping subset. During inference, we invoke the MLLM only when multiple candidates remain; otherwise, we retain the original top-1 prediction. To construct the reinforcement learning training set, we first sampled multiple trajectories for each training instance using the MLLM. Instances for which all sampled trajectories produce identical rewards, or for which the reward range is smaller than 0.3, are discarded because they provide little group-relative learning signal. After filtering, the resulting training sets contain 809 instances for TACoS, 1,199 for Ego4D-NLQ v1, and 1,689 for Ego4D-NLQ v2. 
Each candidate segment is partitioned into consecutive 20-second blocks. If the final block is shorter than 5 seconds, it is merged with the preceding block. Frames are sampled at 2 fps, and the maximum token budget for each block is set to 8,192. 

During reinforcement learning, we sampled $G=8$ complete trajectories for each training instance. Training was conducted on four RTX 6000 GPUs with a per-GPU batch size of 1 and gradient accumulation over two steps. We performed full-parameter optimization with a learning rate of $1\times10^{-6}$, a warmup ratio of 0.05, and a sampling temperature of 0.9.
During inference, the sampling temperature is set to 0.7. We employed a confidence-gated selection strategy: the MLLM-selected candidate is adopted only when $C_{\mathrm{final}}=5$; otherwise, the original top-1 prediction produced by OSGNet is retained. 

\begin{table}[t]
\caption{Performance comparison on Ego4D-NLQ v1. The best results are highlighted in bold.}

  \label{tab: NLQv1}
  \centering
  \resizebox{0.48\textwidth}{!}{
  \begin{tabular}{llccc}
    \toprule
    Method&Venue&R1@0.3 & R1@0.5 & mIoU \\
    \midrule
    InternVideo& \textcolor{gray}{\small CVPRW'22}&15.64& 10.17&-\\
    CONE& \textcolor{gray}{\small ACL'23}&14.15&8.18&-\\
    NaQ& \textcolor{gray}{\small CVPR'23}&19.31& 11.59&- \\
    SnAG& \textcolor{gray}{\small CVPR'24}&15.87&11.26&-\\
    RGNet& \textcolor{gray}{\small ECCV'24}&20.63&12.47&-\\
    OSGNet&\textcolor{gray}{\small CVPR'25}  & 21.97& 15.20&15.18 \\
    HieraMamba& \textcolor{gray}{\small CVPR'26}&18.81&13.04&-\\
    \rowcolor{lightgreen} EpiSelect& & \textbf{23.13}& \textbf{16.39}&\textbf{16.21} \\
    \bottomrule
  \end{tabular}
  }
\end{table}

\begin{table}[t]
\caption{Performance comparison on Ego4D-NLQ v2. The best results are highlighted in bold, and $^*$ denotes results reproduced using the officially released code.}

  \label{tab: NLQv2}
  \centering
  \resizebox{0.48\textwidth}{!}{
  \begin{tabular}{llccc}
    \toprule
    Method&Venue&R1@0.3 & R1@0.5 & mIoU \\
    \midrule
    NaQ& \textcolor{gray}{\small CVPR'23}&24.10& 15.03&- \\
    EgoEnv&\textcolor{gray}{\small NeurIPS'23}&25.37&15.33&-\\
    DeCafNet&\textcolor{gray}{\small CVPR'25} &18.10& 12.55&-\\
    OSGNet$^*$&\textcolor{gray}{\small CVPR'25}  & 27.17& 18.74&18.66 \\ 
    UniTime-SP& \textcolor{gray}{\small NeurIPS'25}&24.79&16.83&17.25\\
    UniTime-Full& \textcolor{gray}{\small NeurIPS'25}&27.09 &18.41 &18.80\\
    TimeLens-8B& \textcolor{gray}{\small CVPR'26}&21.90&14.60&15.70\\
    \rowcolor{lightgreen} EpiSelect& & \textbf{28.58}& \textbf{19.84}&\textbf{19.97} \\
    \bottomrule
  \end{tabular}
  }
\end{table}

\subsection{Performance Comparison}

\textbf{On TACoS.} Table~\ref{tab: TACoS} reports the results on the TACoS test set. EpiSelect consistently improves the OSGNet baseline by 2.38\%, 1.82\%, and 1.87\% at R1@0.3, R1@0.5, and mIoU, respectively. EpiSelect also outperforms UniTime-Full by 2.76\% in mIoU. These results demonstrate that fine-grained reasoning and selection over candidate moments can effectively improve temporal localization, even over strong conventional and MLLM-based baselines.

\textbf{On Ego4D-NLQ v1.} 
Table~\ref{tab: NLQv1} reports the results on the Ego4D-NLQ v1 validation set. EpiSelect improves the OSGNet baseline by 1.16\%, 1.19\%, and 1.03\% at R1@0.3, R1@0.5, and mIoU, respectively. These consistent gains demonstrate that the proposed candidate-level reasoning remains effective in challenging egocentric long-video scenarios, where candidate moments often exhibit substantial visual and semantic similarity.

\textbf{On Ego4D-NLQ v2.} 
As shown in Table~\ref{tab: NLQv2}, EpiSelect further improves the OSGNet baseline by 1.41\%, 1.10\%, and 1.31\% at R1@0.3, R1@0.5, and mIoU, respectively. EpiSelect also outperforms UniTime-Full by 1.43\% at R1@0.5 and 1.17\% at mIoU. These results further demonstrate the effectiveness of candidate-level reasoning and selection, without requiring additional large-scale task-specific post-pretraining for temporal localization.


\begin{table}[t] 
\caption{Comparison with direct candidate selection baselines on TACoS.} 
\label{tab: direct_selection} 
\centering 
\begin{tabular}{lccc} 
\toprule Method & R1@0.3 & R1@0.5 & mIoU \\ \midrule OSGNet & 66.43 & 55.77 & 50.89 \\ 
Direct Selection (SFT) & 65.53 & 54.79 & 50.48 \\ Direct Selection (RL) & 66.71 & 55.96 & 51.03 \\ \rowcolor{lightgreen} EpiSelect & \textbf{68.81} & \textbf{57.59} & \textbf{52.76} \\ 
\bottomrule 
\end{tabular} 
\end{table}

\subsection{Ablation Study}
\textbf{On Episodic Memory.} We evaluated the effectiveness of episodic memory on TACoS by removing the memory construction stage and directly feeding all candidate segments to the MLLM for one-pass comparison. Under the same per-call context budget, this setting requires substantially sparser frame sampling to accommodate all candidates simultaneously. We trained two direct-selection baselines using supervised fine-tuning (SFT) and RL, respectively. In contrast, EpiSelect processes each candidate through shorter temporal blocks and progressively accumulates query-relevant evidence into episodic memory, allowing denser visual observations to be preserved across multiple turns. As shown in Table~\ref{tab: direct_selection}, the SFT baseline scores below OSGNet on all three metrics, while the single-turn RL baseline slightly improves upon OSGNet. EpiSelect achieves the highest scores on all three metrics. These results demonstrate that episodic memory is important for preserving fine-grained, query-relevant evidence and enabling reliable candidate comparison under limited MLLM context budgets.

\textbf{On Inputs for Evidence Synthesis.} Table~\ref{tab:selection_inputs} compares three input configurations for evidence synthesis. Alongside the query, the final step receives candidate segments alone, episodic memories alone, or both. Each configuration is used during both training and evaluation. With video alone, candidates are compared in a single turn, omitting the intermediate turns and their potential-based reward shaping. Using both inputs yields the highest scores on all three metrics. These results suggest that both visual evidence and episodic memory are important for identifying the candidate that best matches the query.

\begin{table}[t]
\caption{Comparison of inputs for evidence synthesis on TACoS.}
\label{tab:selection_inputs}
\centering
\begin{tabular}{ccccc}
\toprule
Video & Memory & R1@0.3 & R1@0.5 & mIoU \\
\midrule
\ding{51} & $\times$ & 66.71 & 55.96 & 51.03 \\
$\times$ & \ding{51} & 65.63 & 55.04 & 50.38 \\
\rowcolor{lightgreen} \ding{51} & \ding{51} & \textbf{68.81} & \textbf{57.59} & \textbf{52.76} \\
\bottomrule
\end{tabular}
\end{table}

\begin{table}[t] 
\caption{Ablation study of the proposed policy optimization components on TACoS. Conf. denotes confidence-aware scoring, Norm. denotes step-wise group-relative normalization, and Credit denotes step-wise credit assignment.}
\label{tab: reward computing} 
\centering 
\begin{tabular}{cccccc} \toprule Conf. & Norm. & Credit & R1@0.3 & R1@0.5 & mIoU \\ \midrule
\ding{55} & \ding{55} & \ding{55} & 67.13 & 56.41 & 51.60 \\ 
\ding{51} & \ding{55} & \ding{55} & 67.81 & 57.09 & 52.12 \\ 
\ding{51} & \ding{51} & \ding{55} & 68.36 & 57.44 & 52.43 \\ 
\rowcolor{lightgreen} \ding{51} & \ding{51} & \ding{51} & \textbf{68.81} & \textbf{57.59} & \textbf{52.76} \\ 
\bottomrule 
\end{tabular} 
\end{table}

\begin{table}[t]
\caption{Average end-to-end inference time per query over the full TACoS test set on a single NVIDIA A100 GPU (40 GB).}
\label{tab: efficiency}
\centering
\begin{tabular}{lcc>{\columncolor{lightgreen}}c}
\toprule
Method & OSGNet & UniTime & EpiSelect \\
\midrule
Time (s/query) & 4.60 & 21.84 & 9.44 \\
\bottomrule
\end{tabular}
\end{table}

\textbf{On Reward Computation.} We conducted ablation studies on TACoS to examine the contribution of different components in Step-wise Policy Optimization. As shown in Table~\ref{tab: reward computing}, removing step-wise credit assignment reduces mIoU from 52.76\% to 52.43\%, a drop of 0.33\%. This result confirms that propagating the final localization signal to intermediate reasoning turns facilitates more effective credit assignment. Step-wise group-relative normalization also contributes to performance. Removing this component decreases mIoU from 52.43\% to 52.12\%, indicating that normalizing rewards separately at each decision point better accommodates the heterogeneous reward distributions encountered across different reasoning states. This effect becomes meaningful when step-wise rewards introduce variation across decision points; with a single shared trajectory-level reward, step-wise and trajectory-wise normalization would otherwise yield equivalent relative advantages. Finally, replacing the confidence-aware score with an IoU-only score further reduces mIoU to 51.60\%, demonstrating the benefit of incorporating prediction confidence into reward computation.


\begin{figure}[t]
  \centering
  \includegraphics[width=\linewidth]{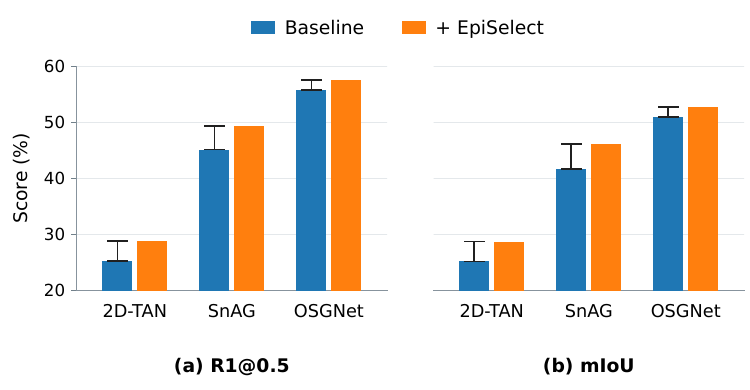}
 \caption{Effect of EpiSelect across three candidate generators on TACoS. All baseline results are obtained using the official codebases. Capped lines indicate absolute gains.}
  \label{fig: retrieval models}
\end{figure}


\textbf{On Candidate Generation.}
Fig.~\ref{fig: retrieval models} evaluates the robustness of EpiSelect to different candidate generators on TACoS. In addition to OSGNet, we used 2D-TAN and SnAG to generate candidate segments and then applied the same EpiSelect framework for subsequent reasoning and selection. EpiSelect improves all metrics for each candidate generator. In particular, mIoU increases by 3.54\%, 4.48\%, and 1.87\% with 2D-TAN, SnAG, and OSGNet, respectively. These results indicate that the proposed candidate-level reasoning framework is not tied to a specific proposal model and can provide consistent gains across different candidate generators.


\subsection{Efficiency Analysis}

We evaluated the inference efficiency of EpiSelect on the TACoS test set using a single NVIDIA A100 GPU (40 GB). As shown in Table~\ref{tab: efficiency}, EpiSelect achieves an average end-to-end inference time of 9.44 s/query over the entire test set, including 4.60 s/query for OSGNet candidate generation. This end-to-end inference time is lower than the 21.84 s/query required by UniTime~\cite{li2025universalvideotemporalgrounding}. 
Although EpiSelect performs multi-turn reasoning, it restricts MLLM inference to compact candidate segments rather than the entire video. Overall, by combining the fast proposal generation of conventional localizers with the fine-grained reasoning capability of MLLMs, EpiSelect achieves a favorable balance between localization accuracy and inference efficiency.

\begin{figure*}[t]
  \centering
  \includegraphics[width=0.9\linewidth]{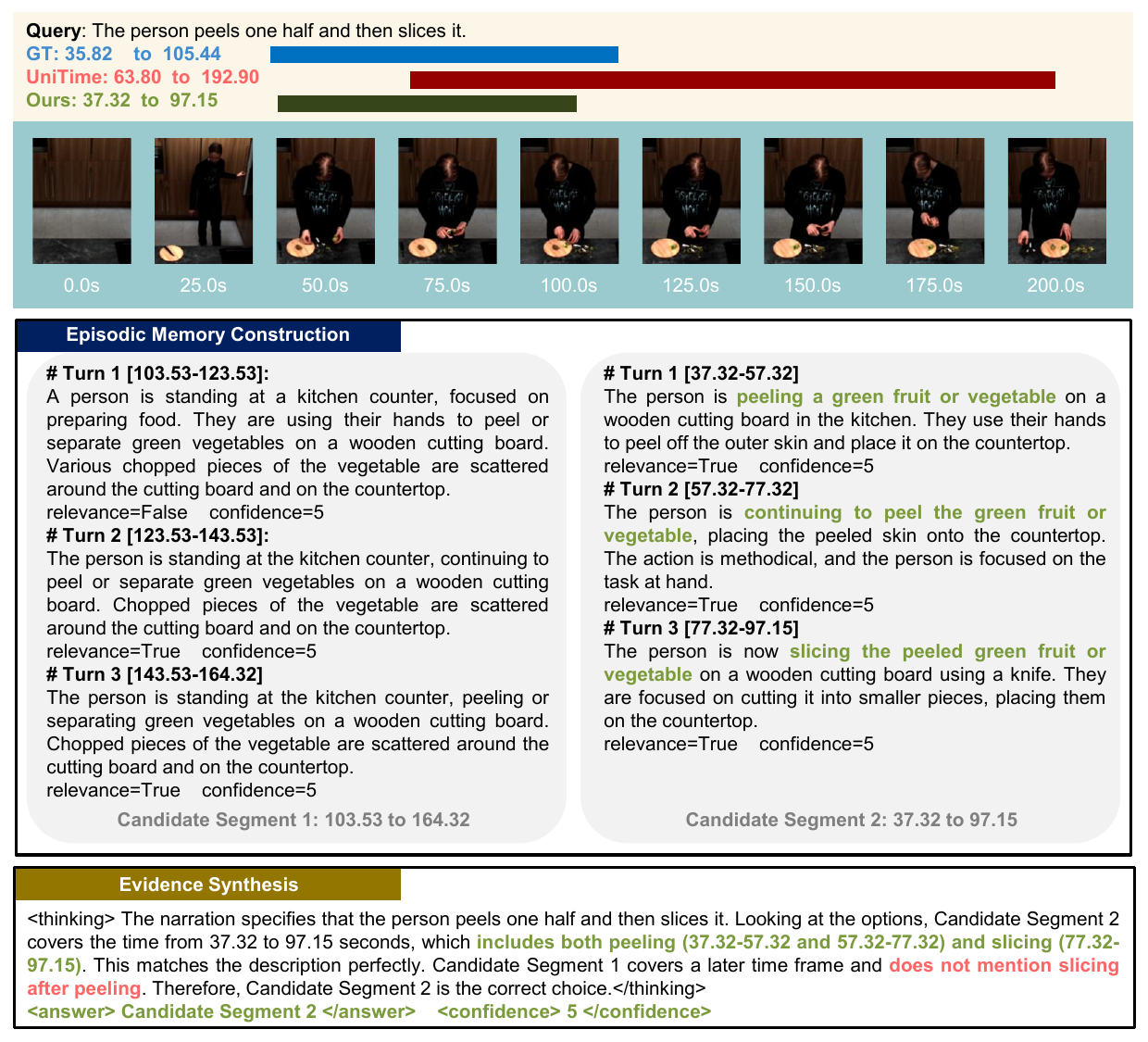}
\caption{Qualitative comparison between EpiSelect and UniTime on TACoS. EpiSelect preserves fine-grained temporal evidence through episodic memory, enabling it to distinguish the target moment from semantically similar hard-negative candidates.} \label{fig: Qualitative Analysis}
\end{figure*}

\subsection{Qualitative Analysis}
\label{subsection: Qualitative Analysis}
We compared EpiSelect with the strong baseline UniTime on TACoS. As illustrated in Fig.~\ref{fig: Qualitative Analysis}, EpiSelect identifies the candidate segment that best matches the query by preserving and comparing fine-grained temporal evidence across candidate moments. In this example, candidate segment 1 contains the peeling action but lacks evidence of the subsequent slicing step required by the query. Through Episodic Memory Construction, EpiSelect preserves this temporal distinction. The Evidence Synthesis stage then compares the accumulated evidence across candidates, rejects candidate segment 1 as a hard negative, and selects the segment containing the complete queried action sequence. By contrast, UniTime does not fully capture the temporal extent of the peeling action and includes unrelated operations in the latter part of its prediction, resulting in a less accurate temporal localization. This example illustrates how temporally structured episodic evidence can help distinguish candidates that share partial semantic content but differ in action completeness and temporal composition.


\section{Conclusion}
In this paper, we propose EpiSelect, an episodic memory-based selection framework for long video moment localization that applies MLLM reasoning to candidate segments efficiently retrieved by a conventional temporal localizer. Specifically, we first partition long candidate segments into multiple input turns and construct an episodic memory, which enables reliable discrimination between positive samples and hard negatives under strict context length constraints. We then aggregate and analyze evidence across all candidate segments to identify the most relevant moment. In addition, we introduce a step-wise policy optimization strategy that alleviates sparse supervision in long-horizon reasoning by providing dense training signals, thereby enabling more accurate credit assignment and stabilizing the localization process. Extensive experiments on multiple benchmarks demonstrate the effectiveness and efficiency of our approach.


\bibliographystyle{IEEEtran}
\bibliography{references}

\ifdefined%
  \clearpage
  \twocolumn[\centering\Large\bfseries Supplementary Material for\\EpiSelect: Episodic Memory-Based Selection for Long Video Moment Localization\par\bigskip]
  \section{Evaluation with Different MLLM Backbones}

We further evaluate our framework with Qwen3.5-9B and GPT-5 on TACoS. Qwen3.5-9B is trained using the same TACoS training data and step-wise policy optimization procedure as Qwen3-VL-Instruct-8B, whereas GPT-5 is evaluated without task-specific training.

\begin{table}[t]
  \caption{Results with different MLLM backbones on TACoS. Both Qwen models were trained on TACoS. GPT-5 was evaluated without task-specific training. The best results are highlighted in bold.}
  \label{tab: supp_backbones}
  \centering
  \resizebox{\linewidth}{!}{%
  \begin{tabular}{lccc}
    \toprule
    MLLM backbone & R1@0.3 & R1@0.5 & mIoU \\
    \midrule
    Qwen3.5-9B & 68.03 & 57.04 & 52.05 \\
    Qwen3-VL-Instruct-8B & \textbf{68.81} & \textbf{57.59} & \textbf{52.76} \\
    GPT-5 & 67.38 & 56.34 & 51.52 \\
    \bottomrule
  \end{tabular}%
  }
\end{table}

As shown in Table~\ref{tab: supp_backbones}, Qwen3.5-9B achieves an mIoU of 52.05, compared with 52.76 for Qwen3-VL-Instruct-8B, supporting the applicability of our training framework to another MLLM backbone. GPT-5 achieves an mIoU of 51.52, suggesting that the episodic memory construction and candidate comparison pipeline can also be applied without task-specific training. Since the training settings differ, the GPT-5 result evaluates the applicability of this inference pipeline rather than the effect of step-wise policy optimization.

\section{Cross-Dataset Transfer}

We evaluate whether our model trained on one dataset can be directly applied to another without additional fine-tuning. As shown in Table~\ref{tab: cross_dataset_transfer}, the TACoS-trained model achieves performance comparable to the NLQ v1-trained model on NLQ v1 and outperforms the NLQ v2-trained model across all three metrics on NLQ v2. These results show that our model can transfer from TACoS to egocentric video localization without target-dataset fine-tuning. In the reverse direction, however, the NLQ v2-trained model performs worse on TACoS than the TACoS-trained model and does not improve upon OSGNet. Thus, the effectiveness of cross-dataset transfer depends on the source and target datasets.

\begin{table}[t]
  \caption{Cross-dataset transfer of our model without target-dataset fine-tuning. In-domain training results and OSGNet alone are included for comparison.}
  \label{tab: cross_dataset_transfer}
  \centering
  \resizebox{\linewidth}{!}{%
  \begin{tabular}{llccc}
    \toprule
    Target dataset & Training dataset & R1@0.3 & R1@0.5 & mIoU \\
    \midrule
    NLQ v1 & NLQ v1 & 23.13 & 16.39 & 16.21 \\
    NLQ v1 & TACoS & 23.54 & 16.24 & 16.33 \\
    \midrule
    NLQ v2 & NLQ v2 & 28.58 & 19.84 & 19.97 \\
    NLQ v2 & TACoS & 29.09 & 19.95 & 20.19 \\
    \midrule
    TACoS & TACoS & 68.81 & 57.59 & 52.76 \\
    TACoS & NLQ v2 & 66.18 & 55.61 & 50.81 \\
    TACoS & -- (OSGNet alone) & 66.43 & 55.77 & 50.89 \\
    \bottomrule
  \end{tabular}%
  }
\end{table}

\section{Transfer to Text-to-Video Retrieval}

We evaluate cross-task transfer on DiDeMo~\cite{hendricks2017localizing} under the text-to-video retrieval setting. We use zero-shot InternVideo2-1B~\cite{wang2024internvideo2} as the base retriever and directly transfer our Qwen3-VL-Instruct-8B model trained on TACoS without additional fine-tuning. Specifically, we replace temporal candidate segments with retrieved video candidates, while keeping the multi-round memory accumulation and candidate comparison process unchanged.

\begin{table}[t]
  \caption{Text-to-video retrieval results on DiDeMo. The base retriever is used in a zero-shot setting, and our model is transferred from TACoS without additional fine-tuning.}
  \label{tab: supp_didemo}
  \centering
  \begin{tabular}{lc}
    \toprule
    Method & R@1 \\
    \midrule
    InternVideo2-1B & 58.62 \\
    InternVideo2-1B + EpiSelect & \textbf{60.32} \\
    \bottomrule
  \end{tabular}
\end{table}

As shown in Table~\ref{tab: supp_didemo}, our method improves R@1 from 58.62\% to 60.32\%, a gain of 1.70\%. These results provide initial evidence that our model trained on TACoS can transfer to text-to-video retrieval without additional fine-tuning.

\section{Confidence Statistics}

The TACoS test set contains 4,001 samples. After removing overlapping proposals, 2,136 samples retain multiple candidate segments. Of these, 1,924 have at least one correct candidate. Within this subset, 1,889 samples receive a final selection confidence score of 5, corresponding to 98.2\% of the subset and 47.2\% of the full test set. Under our inference rule, the MLLM prediction is adopted for these samples; otherwise, the original candidate generator's prediction is retained. These statistics describe the frequency with which the MLLM predictions meet the confidence threshold within the subset containing correct candidates.

\section{Candidate Recall and Selection Gains}

To characterize candidate quality, we report Recall@candidates (RC) at IoU thresholds of 0.3 and 0.5. RC measures the percentage of queries for which at least one candidate segment has an IoU with the ground-truth segment greater than the specified threshold. We compare this candidate recall with the top-1 recall before and after applying our method in Table~\ref{tab: supp_candidate_recall}.

\begin{table}[t]
  \caption{Top-1 recall and candidate recall on TACoS. RC is reported for each candidate generator; a dash indicates that no separate RC value is reported for the results of our method.}
  \label{tab: supp_candidate_recall}
  \centering
  \resizebox{\linewidth}{!}{%
  \begin{tabular}{lcccc}
    \toprule
    Model & R1@0.3 & R1@0.5 & RC@0.3 & RC@0.5 \\
    \midrule
    OSGNet & 66.43 & 55.77 & 76.43 & 63.81 \\
    OSGNet + EpiSelect & \textbf{68.81} & \textbf{57.59} & -- & -- \\
    \midrule
    SnAG & 55.56 & 45.14 & 71.33 & 56.91 \\
    SnAG + EpiSelect & \textbf{61.26} & \textbf{49.41} & -- & -- \\
    \midrule
    2D-TAN & 37.29 & 25.32 & 46.39 & 31.17 \\
    2D-TAN + EpiSelect & \textbf{42.61} & \textbf{28.84} & -- & -- \\
    \bottomrule
  \end{tabular}%
  }
\end{table}

We quantify the fraction of the gap between the original top-1 recall and candidate recall closed by our method as
\begin{equation}
  \frac{\mathrm{R1}_{\mathrm{EpiSelect}}-\mathrm{R1}_{\mathrm{base}}}
       {\mathrm{RC}-\mathrm{R1}_{\mathrm{base}}},
\end{equation}
where all metrics use the same IoU threshold. At an IoU threshold of 0.3, our method closes 23.8\% of this gap for OSGNet, 36.1\% for SnAG, and 58.5\% for 2D-TAN. These values quantify the net recall gains relative to the improvement available within each generator's candidate set.

\section{Qualitative Analysis}
\label{sec: supp_qualitative}

\begin{figure*}[t]
  \centering
  \includegraphics[width=0.9\linewidth]{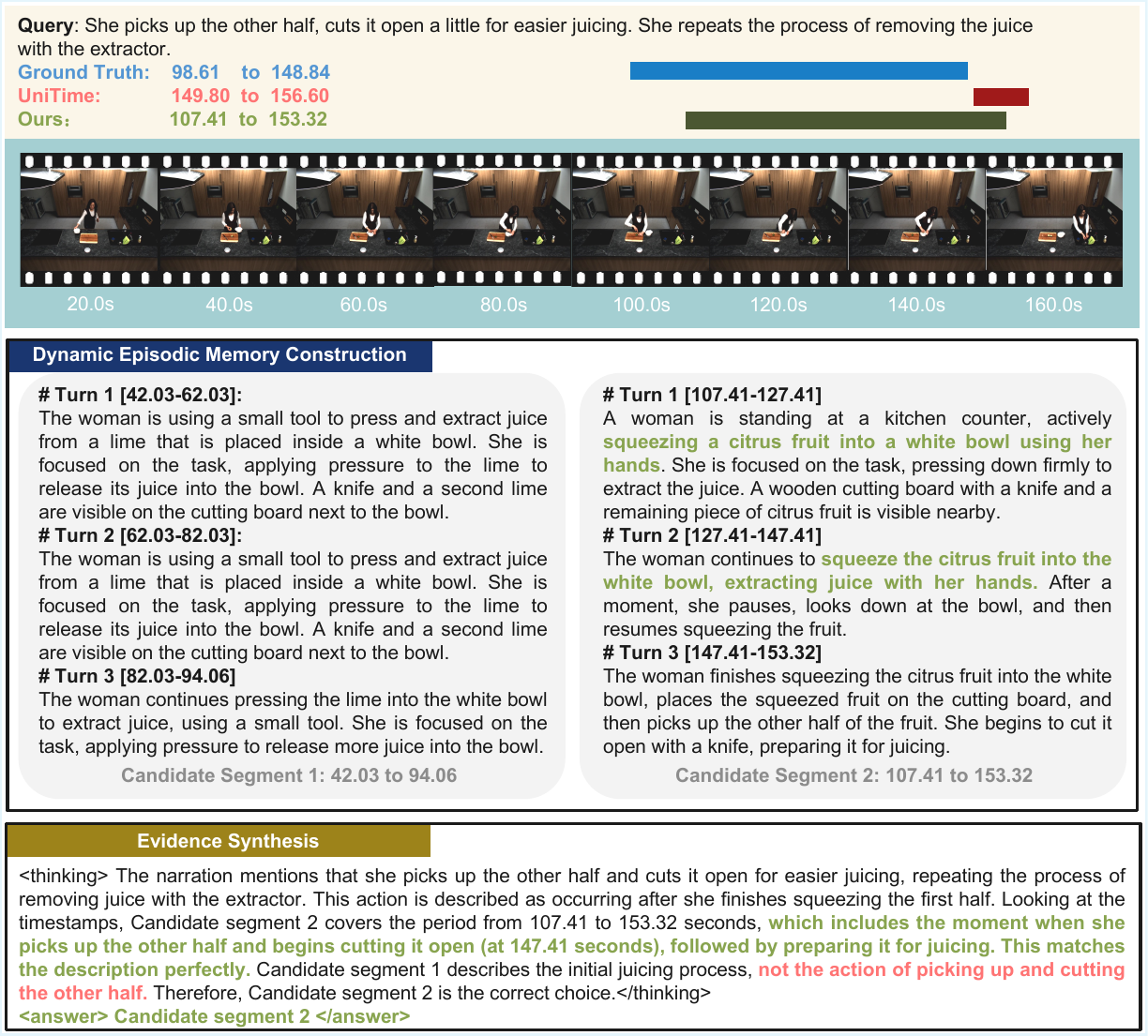}
  \caption{Qualitative comparison with UniTime baseline on TACoS dataset.}
  \label{fig: supp_qualitative}
\end{figure*}

We compare our method with the strong baseline UniTime on the TACoS dataset. As illustrated in Fig.~\ref{fig: supp_qualitative}, our model successfully localizes the segment that best matches the query. This advantage stems from the complementary design of our two-stage framework: the first stage accurately extracts the required actions, while the second stage performs fine-grained comparisons across candidate segments. Specifically, although candidate segment 1 contains the juicing action, it captures only a partial activity and omits the preceding cutting step, leading our model to correctly reject it as a hard negative. In contrast, UniTime predominantly attends to the juicing action and fails to account for the missing cutting action, resulting in an incorrect localization.

\section{Parameter Sensitivity on TACoS}
\begin{table}[t] 
\caption{Ablation of temporal chunk length for Episodic Memory Construction on TACoS.} \label{tab: chunk_length} 
\centering 
\begin{tabular}{lccc} 
\toprule 
Chunk Length & R1@0.3 & R1@0.5 & mIoU \\ 
\midrule 10 s & 67.06 & 56.24 & 51.40 \\ 20 s & \textbf{68.81} & \textbf{57.59} & \textbf{52.76} \\ 
30 s & 67.86 & 57.06 & 51.99 \\ 
\bottomrule 
\end{tabular} 
\end{table}

\textbf{On Chunk Length.} We investigated the effect of temporal chunk length on TACoS using 10-, 20-, and 30-second chunks, while fixing the maximum visual token budget at 8,192 for each reasoning turn. Shorter chunks provide finer temporal granularity and more visual capacity per second, but require more interaction turns to process the same candidate segment. Conversely, longer chunks reduce the number of turns at the cost of lower visual density within each chunk.
As shown in Table~\ref{tab: chunk_length}, 20-second chunks achieve the best performance across all three metrics, reaching an mIoU of 52.76, compared with 51.40 and 51.99 for 10- and 30-second chunks, respectively. This result suggests that a moderate chunk length provides a better balance between fine-grained visual evidence and long-horizon reasoning efficiency, supporting our default choice of 20 seconds for Episodic Memory Construction.


\begin{table}[t] 
\caption{Ablation of the number of candidate segments on TACoS.} 
\label{tab: candidate_number} 
\centering 
\begin{tabular}{cccc} 
\toprule $K$ & R1@0.3 & R1@0.5 & mIoU \\
\midrule 
3 & 68.13 & 56.96 & 52.21 \\ 5 & \textbf{68.81} & \textbf{57.59} & \textbf{52.76} \\ 
10 & 66.13 & 55.74 & 50.98 \\ 
\bottomrule 
\end{tabular} 
\end{table}

\textbf{On Candidate Number.} We evaluated the effect of the number $K$ of retrieved candidates before overlap filtering on TACoS, with $K$ set to 3, 5, and 10. As shown in Table~\ref{tab: candidate_number}, $K=5$ achieves the best performance across all three metrics, with an mIoU of 52.76, compared with 52.21 and 50.98 for $K=3$ and $K=10$, respectively. A smaller $K$ may reduce the coverage of potentially relevant moments, whereas using a larger $K$ may retain more low-quality or semantically similar distractors after filtering and increase the complexity of cross-candidate reasoning. These results suggest that $K=5$ provides a favorable balance between candidate coverage and selection difficulty, and we therefore adopted this setting by default.

\section{Reward Curves During Training}
Fig.~\ref{fig: reward} shows that the step-wise formulation yields faster and more stable optimization than trajectory-level supervision.

\begin{figure}[t]
  \centering
  \includegraphics[width=\linewidth]{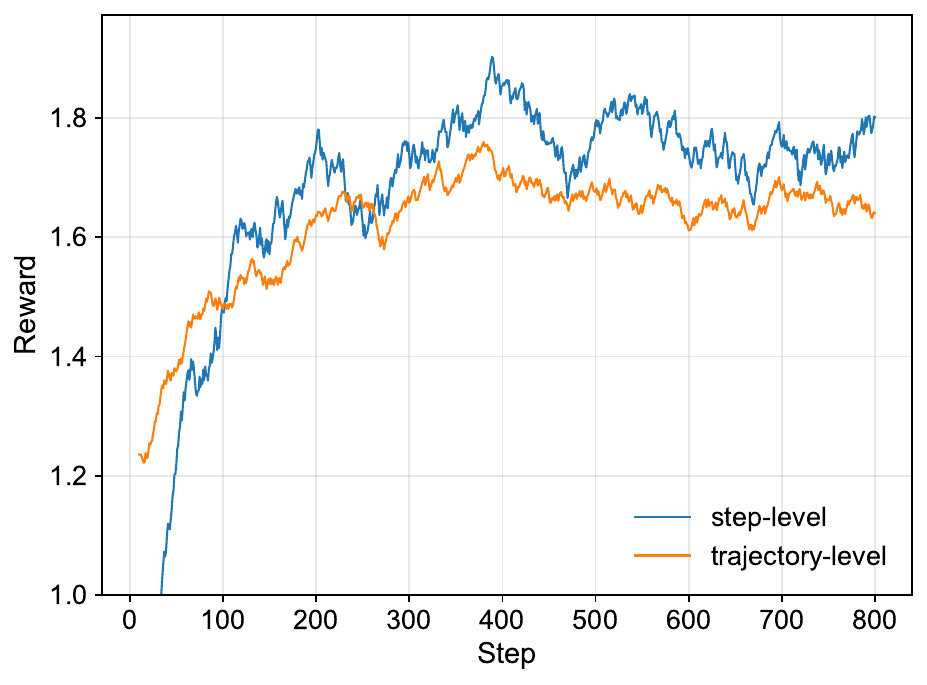}
\caption{Comparison of step-level and trajectory-level reward curves over training steps.}
  \label{fig: reward}
\end{figure}
  \clearpage
  \twocolumn[\centering\Large\bfseries Supplementary Material for\\EpiSelect: Episodic Memory-Based Selection for Long Video Moment Localization\par\bigskip]

\fi

\end{document}